\pdfoutput=1
\documentclass[10pt, letterpaper, logo, twocolumn]{noitom_robotics}
\usepackage{multirow}

\newcommand{\cmark}{\textcolor{green!55!black}{\ding{51}}}
\newcommand{\xmark}{\textcolor{red!80!black}{\ding{55}}}

\hypersetup{
  pdftitle={InterHarness: Agentic Synthesis of Diverse Dexterous Humanoid Loco-Manipulation},
  pdfauthor={Yufei Zhu, Runyi Yu, Yinhuai Wang, Xingyu Chen, Tao Huang, Mengyang Li, Yushi Du, Qifeng Chen, Ping Tan, Ruoli Dai, Yuexin Ma, Lei Han},
}
\title{InterHarness: Agentic Synthesis of Diverse\\Dexterous Humanoid Loco-Manipulation}
\runningtitle{InterHarness: Agentic Synthesis of Diverse Dexterous Humanoid Loco-Manipulation}

\newcommand{\website}{https://zhuyf456.github.io/InterHarness/}
\makeatletter
\gdef\@author{%
{\Authfont
Yufei Zhu$^{1,2}$\quad
Runyi Yu$^{3\dagger}$\quad
Yinhuai Wang$^{3}$\quad
Xingyu Chen$^{1,4}$\quad
Tao Huang$^{1,5}$\quad
Mengyang Li$^{2}$\\[2pt]
Yushi Du$^{6}$\quad
Qifeng Chen$^{3}$\quad
Ping Tan$^{3}$\quad
Ruoli Dai$^{1}$\quad
Yuexin Ma$^{2\dagger}$\quad
Lei Han$^{1\dagger}$\par}%
\vspace{6pt}%
{\Affilfont
$^{1}$\,Noitom Robotics \quad
$^{2}$\,ShanghaiTech University \quad
$^{3}$\,The Hong Kong University of Science and Technology\\[1pt]
$^{4}$\,The Hong Kong University of Science and Technology (Guangzhou)\\[1pt]
$^{5}$\,Shanghai Jiao Tong University \quad
$^{6}$\,The University of Hong Kong\par}%
}
\makeatother

\correspondingauthor{Runyi Yu, Yuexin Ma, Lei Han ($^{\dagger}$)}

\renewcommand{\teaserimage}{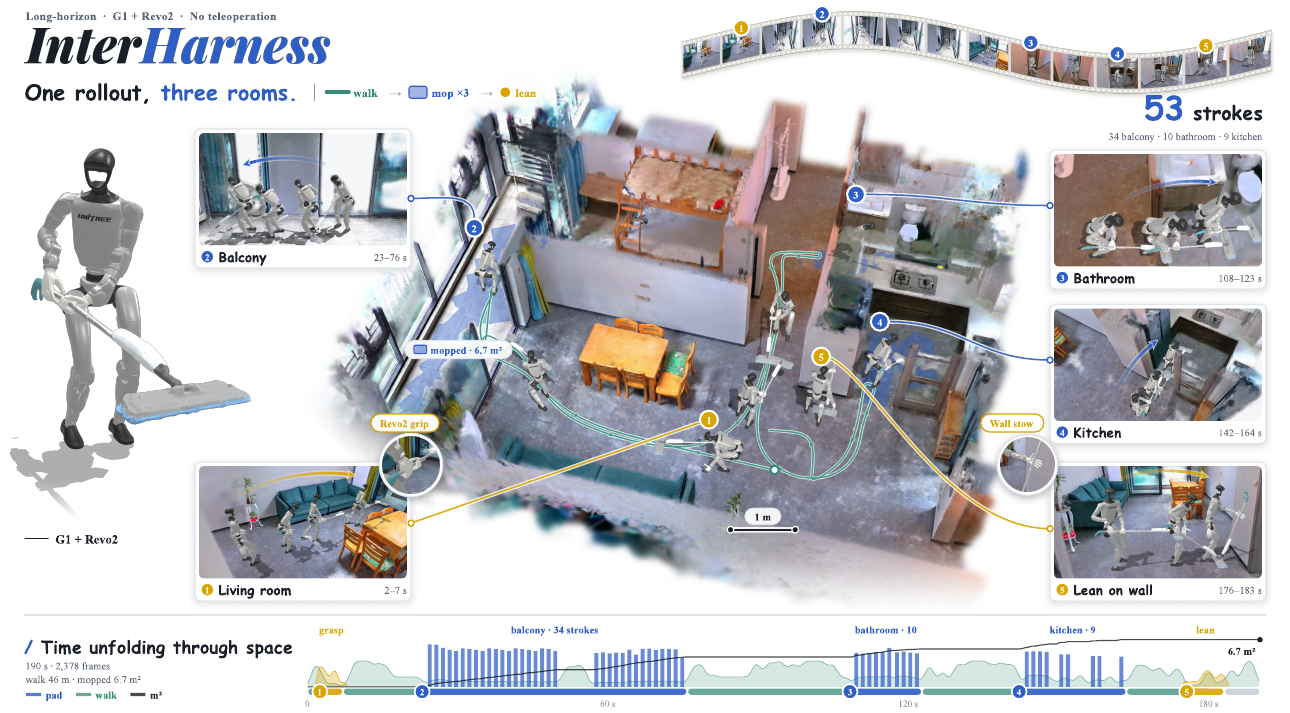}
\renewcommand{\teasercaption}{\textbf{A long-horizon task composed from reusable skills.} The coding agent writes this task as one program that chains library skills (grasp, walk, mop and place), each with its checks. In one continuous 190\,s rollout without teleoperation, a Unitree G1 with Revo2 hands grasps a mop, mops the balcony, the bathroom and the kitchen, and leans the mop against a wall. \emph{Center:} the walked route (teal, 46\,m) and the floor swept by the mop pad (blue, 6.7\,m$^2$) over a reconstruction of the apartment. \emph{Cards:} phases \textcircled{\scriptsize 1}--\textcircled{\scriptsize 5} with their time spans. \emph{Bottom:} the 53 pad strokes, the walking speed and the mopped area over time.}

\begin{document}
\maketitle

\section*{\centering Abstract}
General-purpose humanoid loco-manipulation in human environments demands large-scale, diverse whole-body interaction data with dexterous hand-object contact. Teleoperation demands skilled operators, while motion capture or video retargeted to a robot imposes human contacts on a different body, leaving hands inside objects and feet sliding. We present \emph{InterHarness}, a simulation harness where a coding agent synthesizes embodiment-native data without task demonstrations by writing programs over a growing skill library. Each skill pairs code-planned kinematic references with physics-validated grasps on the robot's own hand, a sparse whole-body tracker, and executable checks. A vision-language critic reviews rendered rollouts, and the agent turns each critique into a new check, so passing programs scale unattended. Our key insight is that \emph{composition lowers the cost of diversity}: as the library grows, new complex tasks reuse existing skills and accumulated checks, requiring less new code and critique. In one week, the coding agent wrote more than 60 task programs for the G1 and H2 humanoids and SMPL-X, from pick-and-place to mopping three rooms in one 190\,s rollout, and produced over 70\,h of checked data on the G1 alone. Evaluated on the G1 and H2 against UMR-retargeted GRAB and OMOMO, InterHarness reduces hand-object penetration from 30--47\% to under 1\% of frames and object floating from 10--35\% to at most 1\% of transport frames, while achieving higher motion diversity. We hope InterHarness lowers the barrier to synthesizing functional dexterous loco-manipulation data, turning a specialized, labor-intensive process into a routine task anyone can accomplish effortlessly.

\begin{table*}[t]
\caption{\textbf{Recent works that produce humanoid-object interaction data.} \emph{No task demo:} requires no human teleoperation, motion capture or reference video per task. \emph{Dexterous hands:} the fingers follow individual targets and do not only open or close. \emph{Skill reuse:} composes reusable skills to synthesize new task data.}
\label{tab:related}
\centering
\footnotesize
\setlength{\tabcolsep}{5pt}
\begin{tabularx}{\textwidth}{lll*{6}{>{\centering\arraybackslash}X}}
\toprule
\multicolumn{3}{c}{\textbf{Data Properties}} & \multicolumn{6}{c}{\textbf{Capabilities}} \\
\cmidrule(r){1-3} \cmidrule(l){4-9}
\begin{tabular}{@{}l@{}}Method\end{tabular} & \begin{tabular}{@{}l@{}}Source\end{tabular} & \begin{tabular}{@{}l@{}}Embodiments\end{tabular} & \begin{tabular}{@{}c@{}}No Task\\Demo\end{tabular} & \begin{tabular}{@{}c@{}}Dexterous\\Hands\end{tabular} & \begin{tabular}{@{}c@{}}Cross-\\Embod.\end{tabular} & \begin{tabular}{@{}c@{}}Skill\\Reuse\end{tabular} & \begin{tabular}{@{}c@{}}Agent-\\Written\end{tabular} & \begin{tabular}{@{}c@{}}Growing\\Checks\end{tabular} \\
\midrule
LocoMan \citep{zhu2026locoman}                   & Teleop     & G1               & \xmark & \xmark & \xmark & \xmark & \xmark & \xmark \\
HUMANO \citep{fu2026humano}                      & Teleop     & G1               & \xmark & \cmark & \xmark & \xmark & \xmark & \xmark \\
HumanoidDojo \citep{guo2026humanoiddojo}         & Teleop     & G1               & \xmark & \cmark & \xmark & \xmark & \xmark & \xmark \\
HumanoidMimicGen \citep{lin2026humanoidmimicgen} & One demo   & G1               & \xmark & \xmark & \xmark & \xmark & \xmark & \xmark \\
\midrule
OmniContact \citep{yu2026omnicontact}            & Mocap      & G1               & \xmark & \xmark & \xmark & \xmark & \xmark & \xmark \\
InterMimicGen \citep{zhang2026intermimicgen}     & Mocap      & G1, T1, K1, Vega & \xmark & \cmark & \cmark & \xmark & \xmark & \xmark \\
GRAIL \citep{xie2026grail}                       & Gen. video & G1               & \xmark & \xmark & \xmark & \xmark & \xmark & \xmark \\
RoboHome \citep{zhang2026robohome}               & Gen. video & G1, RP1, Luna    & \xmark & \xmark & \cmark & \cmark & \cmark & \xmark \\
ReEnact \citep{chen2026reenact}                  & Video      & G1               & \xmark & \cmark & \xmark & \xmark & \cmark & \xmark \\
MOTIO \citep{spatialtemporalai2026motio}         & Video      & G1               & \xmark & \cmark & \xmark & \cmark & \cmark & \xmark \\
\midrule
HuScale \citep{cai2026huscale}                   & Synthesis  & G1               & \cmark & \cmark & \xmark & \cmark & \cmark & \xmark \\
\rowcolor{gray!10}
\textbf{InterHarness (ours)}                     & Synthesis  & G1, H2, SMPL-X   & \cmark & \cmark & \cmark & \cmark & \cmark & \cmark \\
\bottomrule
\end{tabularx}
\end{table*}

\section{Introduction}
\label{sec:intro}

Humanoid robots with five-fingered hands are meant to work where people work, fetching an object from under a
table, carrying it up stairs or mopping a floor. Whether such skills are learned as visuomotor policies
\citep{nvidia2025gr00t} or as references for a whole-body controller
\citep{luo2026sonic,li2026anybody}, they need data that pairs whole-body motion with dexterous
hand-object contact across many objects, scenes and tasks.

Such data remains scarce because both of its current sources fall short. Human teleoperation \citep{ze2026twist2,luo2026sonic}
records on the robot itself, but every episode needs a skilled operator in real time, and a VR-teleoperated
demonstration takes about five times as long as the same grasp done by a person \citep{qiu2025humanoid}. The other source is human-object
interaction, captured with motion capture \citep{li2023omomo,taheri2020grab,lu2025humoto,ji2026hiphi} or reconstructed from video
\citep{weng2025hdmi,wu2026sugar}, then retargeted to the robot
\citep{yang2026omniretarget}. Retargeting imposes human contacts on a body
whose proportions, reach and hands differ from a person's. The retargeted hands then penetrate the object or lose
contact with it, which contact-aware retargeters reduce but do not remove
\citep{yang2026omniretarget,cao2026umr}. Both sources need a human
demonstration of every task, which augmentation can vary across objects and layouts
\citep{yang2026omniretarget,zhang2026intermimicgen} but not replace.

We instead synthesize the data in simulation on the robot's own body, without a human demonstration of the task. Prior
work has reduced the demonstrations each task needs \citep{mandlekar2023mimicgen,lin2026humanoidmimicgen} or
removed them by composing planned motions \citep{zhu2026manipsynth,cai2026huscale}, and
language models write robot programs and grow skill libraries \citep{liang2023cap,lu2026aspire},
but concurrent coding-agent systems for humanoids still rely on reference videos
\citep{chen2026reenact,spatialtemporalai2026motio,zhang2026robohome} (Sec.~\ref{sec:related}). For whole-body dexterous loco-manipulation, two
difficulties remain. \emph{First}, every task needs its own choreography, because where to stand, which hand to use,
how to get down to the floor and how to hold a mop all change from task to task. \emph{Second}, the errors that make such data
unusable, such as a wrist past its limit, a finger inside the object or a heel sliding on the floor, are easy to
miss.

\begin{figure*}[t]
\centering
\includegraphics[width=\textwidth]{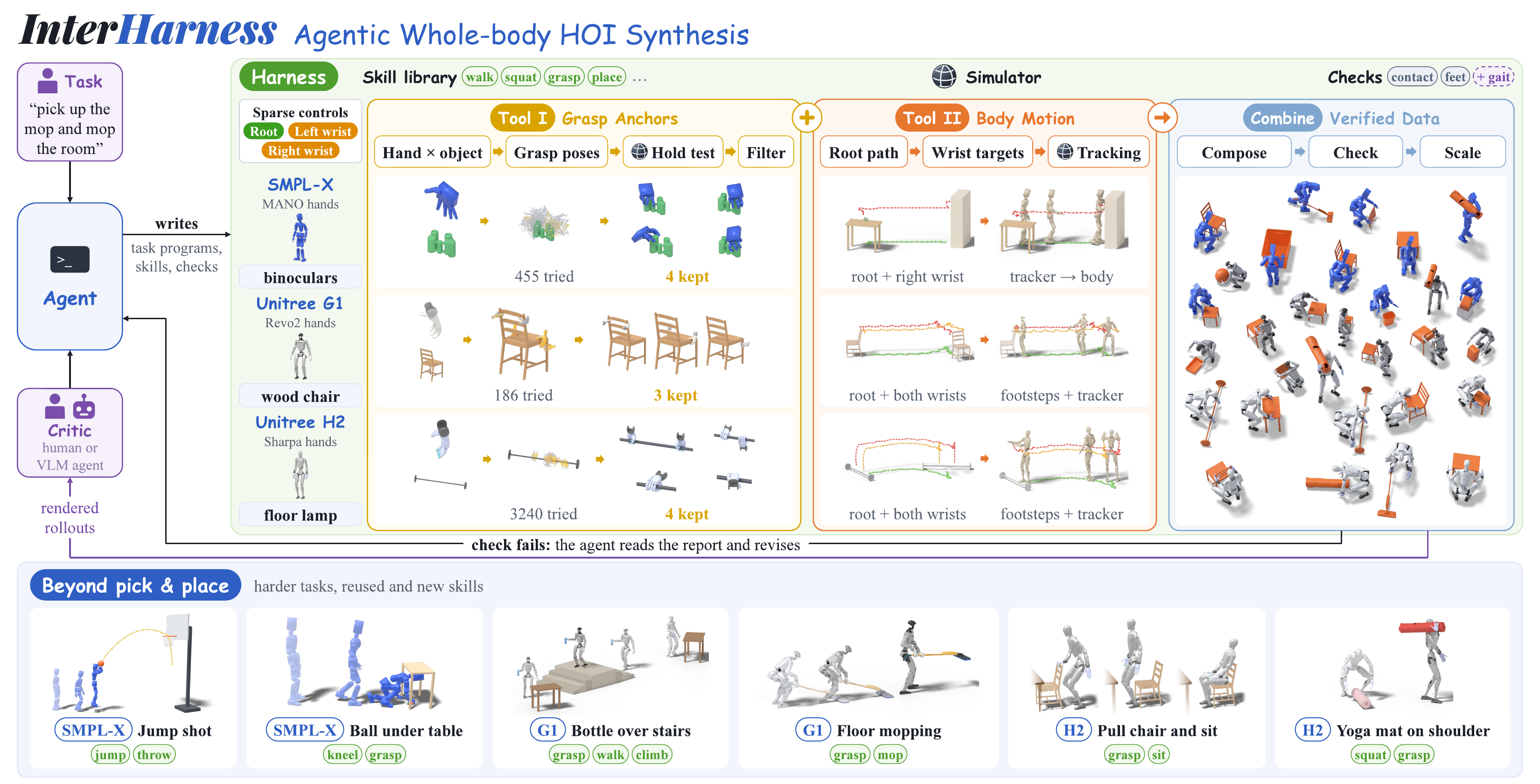}
\caption{\textbf{The InterHarness pipeline.} A coding agent turns a task in words into a program over a library of
skills, and each row is a worked example on one body. Tool~I keeps the grasps that hold in simulation (gold), and
Tool~II turns sparse keypoint targets into whole-body motion. A failed check sends its report back to the agent, which
revises the program. A vision-language critic then watches rendered rollouts and points out what still looks wrong,
and each remark becomes a new check (purple) for all later programs. Sequences that pass every check are kept, and the
finished program runs at scale. The library grows with every task, so later tasks reuse more skills and inherit more
checks, lowering the cost of synthesizing complex tasks.}
\label{fig:pipeline}
\end{figure*}

We present \textbf{InterHarness}, an agentic harness for humanoid-object interaction (Fig.~\ref{fig:pipeline}). A coding agent
writes each task as a program over a growing library of atomic skills: walking on flat ground, stairs and slopes,
squatting, sitting, grasping, placing, and pushing and pulling. Each skill plans a kinematic reference on the robot's
own body, from a root path and footholds to arm motion and wrist poses, and carries executable checks on the task, contacts, feet and joint limits,
and on torques and balance where the tracker is not used. A sparse whole-body tracker, trained once per body on embodiment-agnostic retargeted human
motion \citep{li2026anybody}, follows its torso, wrist and ankle keypoints in simulation. Grasps are synthesized and validated
in physics on the robot's own hands \citep{chen2025dexonomy}. A separate vision-language agent acts as the critic. It
watches a rendered rollout and names what looks wrong, such as a wrist that bends at the grasp. The coding agent turns each remark into a measurement and a reusable check, revises the program until it
passes, and holds every later program to the same check. Programs that pass then run unattended over objects,
scenes and layouts.

Our key insight is that \textbf{\emph{composition lowers the cost of diversity}}. A new complex task mostly recombines
existing skills, so it needs few new ones, and the checks gathered from earlier critiques catch more of its errors, so the
critique it needs falls as the library grows. Because every skill queries the target body's own kinematics, grasps and
tracker, the same harness transfers cleanly across distinct morphologies without human retargeting. With InterHarness, a
coding agent has written more than 60 task programs across the Unitree G1 with 6-DoF Revo2 hands, the Unitree H2 with
22-DoF Sharpa Wave hands and SMPL-X with MANO hands, from pick-and-place over stairs and sitting on a chair to takeout
delivery, doing laundry and mopping three rooms in one 190\,s rollout (Figs.~\ref{fig:teaser} and~\ref{fig:skill-comp}).
Verified rollouts can further be replayed across furnished indoor rooms to render diverse third-person and egocentric
RGB observations for visuomotor policy learning without re-planning (Fig.~\ref{fig:egocentric}). On the GRAB and OMOMO
objects, our G1 and H2 datasets reduce both hand-object penetration and object floating by over 30$\times$ compared to
retargeted mocap, while achieving higher motion diversity and nearly matching the human-likeness of real mocap. Our
contributions are as follows.

\begin{itemize}
  \item \textbf{Agentic synthesis harness.} InterHarness lets a coding agent write loco-manipulation tasks as programs
        over a growing library of robot-native skills that carry executable checks.
  \item \textbf{Critique-to-check loop.} A vision-language critic reviews rendered rollouts and the coding agent turns
        each remark into a reusable check, so that passing programs scale without supervision.
  \item \textbf{A large-scale, low-artifact dataset.} We contribute a continuously growing whole-body dexterous
        interaction dataset synthesized by a coding agent with InterHarness, already exceeding 70\,h of verified motion
        for the G1 alone in one week alongside additional data for the H2 and SMPL-X.
\end{itemize}

\section{Related Work}
\label{sec:related}


\textbf{Data from humans.} Teleoperation records directly on the robot through whole-body tracking systems
\citep{he2024h2o,he2025omnih2o,fu2025humanplus,ze2026twist2,luo2026sonic} or isomorphic exoskeleton cockpits
\citep{ben2025homie}, and recent benchmarks teleoperate a simulated G1 for every trajectory
\citep{zhu2026locoman,fu2026humano,guo2026humanoiddojo}. Human-object motion capture offers another source, from
tabletop and room-scale datasets \citep{taheri2020grab,li2023omomo,lu2025humoto} to large-scale high-precision
benchmarks: HiPHI captures over 617\,h of optical mocap, including 245\,h of human-object interaction
\citep{ji2026hiphi}, and OmniContact captures 22\,h for humanoid loco-manipulation \citep{yu2026omnicontact}. Recent pipelines
also extract interactions from real human videos \citep{allshire2025videomimic,weng2025hdmi,wu2026sugar} or generated
videos \citep{xie2026grail,wang2026prism}. All such human data must be retargeted to the robot
\citep{araujo2026gmr}. Contact-aware and dexterous retargeters preserve body-object relations or hand contacts by
optimization \citep{yang2026omniretarget,cao2026umr,shin2026hoiretarget,lu2026emr}, and InterMimicGen expands
retargeted mocap with task-preserving edits that a physics tracker must complete \citep{zhang2026intermimicgen}. Even
so, every new task still begins from human data, and purely kinematic retargeting cannot ensure balance or feasible
contact forces.


\textbf{Data augmentation and synthesis.} MimicGen adapts a few human demonstrations to new object poses
\citep{mandlekar2023mimicgen}, and HumanoidMimicGen extends this paradigm to loco-manipulation on the G1 from one
teleoperated demonstration per task, using hand-annotated skill segments and ordering constraints
\citep{lin2026humanoidmimicgen}. Composing planned grasps with whole-body motion removes the need for human
demonstrations altogether \citep{zhu2026manipsynth}. The closest demonstration-free method, HuScale, composes atomic
skills calibrated at keyframes, by a person or a language model, for a single G1 and keeps rollouts solely by their
final outcome \citep{cai2026huscale}. While compositional synthesis avoids per-task teleoperation, relying on a fixed
single-embodiment setup or coarse outcome-only filtering still leaves subtle contact and motion artifacts unchecked.

\textbf{Coding agents for robotic control and data generation.} Language models have been used to write robot control
programs \citep{liang2023cap}, grow reusable skill libraries \citep{wang2023voyager,lu2026aspire} and generate
simulation tasks \citep{wang2024gensim}. More recently, coding agents directly control physical manipulators through
iterative code execution and visual feedback \citep{jia2026agp}, solve long-horizon dexterous tasks whose verified
trajectories supervise visuomotor policies \citep{shen2026embodiedswe}, and iteratively refine data-generation code
from policy failures \citep{zhu2026adc}. For humanoid robots specifically, HumanoidGen uses LLM reasoning over atomic
operations and spatial constraints to generate bimanual dexterous manipulation data \citep{jing2025humanoidgen}, while
three concurrent coding-agent systems target whole-body loco-manipulation using video references: ReEnact compiles an
agent's specification of a human video into whole-body dexterous motion \citep{chen2026reenact}, MOTIO programs a G1
with Revo2 hands from human-action videos and motion references, taking a median of 2.8 calendar hours per skill to
reach human approval \citep{spatialtemporalai2026motio}, and RoboHome pairs whole-home scene generation with
agent-written programs guided by generated reference videos across multiple bodies, controlling hands via open/close
actions rather than individual finger targets \citep{zhang2026robohome}. In contrast, InterHarness needs no human
demonstration or reference video, synthesizes whole-body dexterous loco-manipulation across three bodies with one
harness, and replaces manual approval with a critique-to-check loop that accumulates executable checks across tasks
(Table~\ref{tab:related}).

\section{Method}
\label{sec:method}

Given a natural-language task specification, such as ``pick up the chair and carry it over the stairs'', InterHarness
generates verified sequences $\tau$ of body, finger and object motion through an agent-written program. We target three
embodiments: a Unitree G1 with 6-DoF BrainCo Revo2 hands, a Unitree H2 with 22-DoF Sharpa Wave hands and SMPL-X
\citep{pavlakos2019smplx} with MANO hands for human animation. As shown in Fig.~\ref{fig:pipeline}, the harness
comprises two core tools, a skill library built on them, a physics simulator and executable checks. An external coding
agent interfaces with this harness to write each task as a program $P$. At runtime, $P$ samples a scene $\xi\sim p_P$,
plans a motion sequence and retains it only when all applicable checks pass,
\begin{equation}
\mathcal{D}_P=\bigl\{\,\tau=P(\xi)\;\big|\;\xi\sim p_P,\;\; m_c(\tau)\le\epsilon_c\;\;\forall c\in\mathcal{C}_P\bigr\},
\label{eq:kept}
\end{equation}
where each check $c$ bounds a violation metric $m_c$ by a threshold $\epsilon_c$, and $\mathcal{C}_P$ collects the
checks from the skills invoked by $P$, the task goal and prior critiques, as detailed in Sec.~\ref{sec:agent}.

\subsection{Two tools}
\label{sec:tools}

\textbf{Tool I, grasps validated in physics.} Candidate grasps are synthesized directly for each embodiment's own hand,
modeled free-floating without the arm \citep{chen2025dexonomy}, and retained only if they pass a physical hold test in
MuJoCo \citep{todorov2012mujoco}. Because kinematic hand-object candidates frequently slip or eject the object under
realistic contact dynamics, physical validation filters heavily across embodiments and objects: Fig.~\ref{fig:pipeline}
shows 4 of 455 grasps kept for binoculars on SMPL-X, 3 of 186 for a wooden chair on the G1 and 4 of 3240 for a floor
lamp on the H2. A grasp passes if all fingers close simultaneously while displacing the object by at most 1\,cm, and
the object remains held under a 12\,cm lift, 1.5 times gravity, 31$^\circ$ tilts and shaking. Because the object shifts
slightly as the fingers make contact, we record its settled pose $\mathbf{T}_{\mathrm{o}}^{\mathrm{settle}}$ relative
to the hand and update the stored object-frame wrist anchor to
$(\mathbf{T}_{\mathrm{o}}^{\mathrm{settle}})^{-1}\mathbf{T}_{\mathrm{w}}$. Anchoring wrist targets to the settled
grasp ensures that closing fingers conform cleanly to the object surface without penetration.

\textbf{Tool II, a sparse whole-body tracker.} We train one whole-body tracker per embodiment, for SMPL-X as well as
the G1 and H2, in mjlab \citep{zakka2026mjlab} on the BONES-SEED motion capture dataset \citep{luo2026sonic} retargeted
to each body. Training follows the staged recipe of AnyBody \citep{li2026anybody}, an embodiment-agnostic
keypoint-conditioned controller. To improve tracking accuracy, the first stage trains a full-reference teacher with
SuperMimic \citep{liao2026supermimic}, which optimizes the policy through a learned differentiable world model. Later
stages distill this teacher into a sparse tracker conditioned only on the torso pose $\mathbf{T}^{0}_t$, the wrist
poses $\mathbf{T}^{\mathrm{l}}_t,\mathbf{T}^{\mathrm{r}}_t$ and the ankle positions
$\mathbf{p}^{\mathrm{l}}_t,\mathbf{p}^{\mathrm{r}}_t$. Given these sparse targets, the tracker of embodiment $b$ rolls
out whole-body motion in simulation,
\begin{equation}
\hat{\mathbf{q}}_{1:T}=\Pi_b(\mathbf{u}_{1:T}),\qquad
\mathbf{u}_t=(\mathbf{T}^{0}_t,\mathbf{T}^{\mathrm{l}}_t,\mathbf{T}^{\mathrm{r}}_t,\mathbf{p}^{\mathrm{l}}_t,
\mathbf{p}^{\mathrm{r}}_t).
\label{eq:sparse}
\end{equation}
During flat-ground walking on the G1, the tracker's feet can land up to 8\,cm away from planned footholds, which risks
colliding with nearby furniture or missing narrow clearances. To eliminate foothold drift while preserving the natural
gait dynamics produced by physics tracking, we retain the tracker's pelvis motion at gait frequency, align the pelvis
trajectory onto the planned path and fit the legs to the planned footholds by inverse kinematics. On stairs, where a
flat-ground tracker would otherwise trip, capped spring-damper assist forces pull the pelvis and swinging feet toward
their planned trajectories during rollout (Fig.~\ref{fig:stairs}a,c),
\begin{equation}
\mathbf{f}_t = \mathrm{clip}_{f_{\max}}\bigl(k_p(\mathbf{x}_t^{\mathrm{ref}} - \mathbf{x}_t) + k_d(\dot{\mathbf{x}}_t^{\mathrm{ref}} - \dot{\mathbf{x}}_t)\bigr),
\label{eq:assist}
\end{equation}
where $\mathrm{clip}_{f_{\max}}$ bounds the assist magnitude so the applied wrenches remain modest relative to the
327\,N body weight of the G1.

\subsection{Robot-native skills}
\label{sec:skills}

\begin{figure*}[t]
\centering
\includegraphics[width=\textwidth]{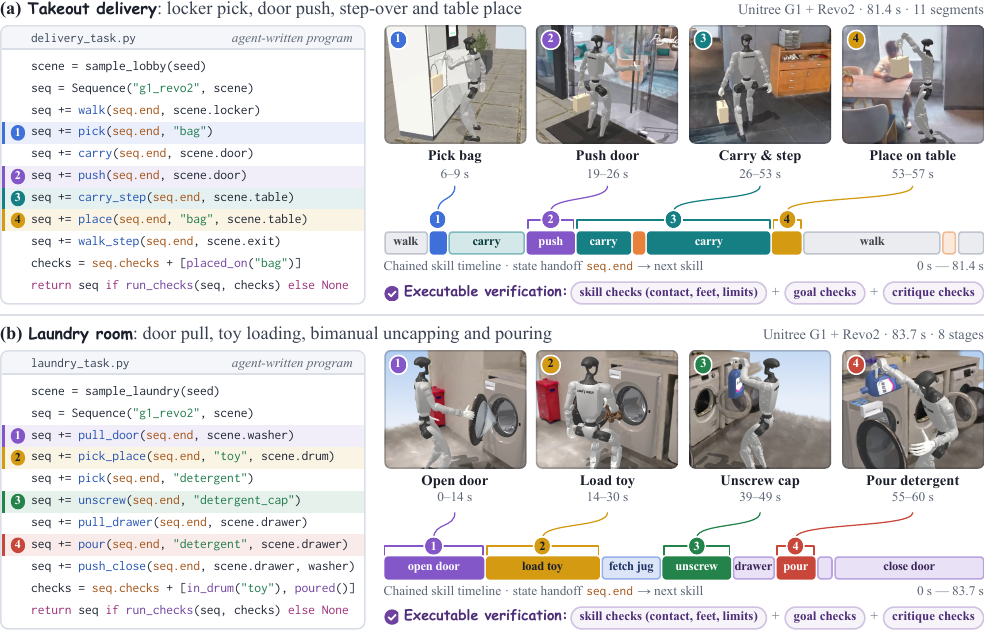}
\caption{\textbf{Composing long-horizon tasks from reusable library skills.} Two illustrative agent-written programs for the Unitree G1 with Revo2 hands: (a) takeout delivery over 81.4\,s, chaining locker pick, door push, step-over carry and table placement, and (b) a laundry room rollout over 83.7\,s, chaining washer-door pull, plush-toy loading, bimanual uncapping, detergent pouring and closing. \emph{Left:} high-level programs chain existing skills through state handoff \emph{seq.end} without re-implementing atomic skill internals, then aggregate skill, goal and accumulated critique checks. \emph{Right:} corresponding simulated keyframes and full skill-chaining timelines, matched by phase numbers \textcircled{\scriptsize 1}--\textcircled{\scriptsize 4}.}
\label{fig:skill-comp}
\end{figure*}

Each skill plans a kinematic reference directly on the target embodiment's own morphology, retrieves physics-validated
grasps from Tool~I, passes its sparse keypoint targets $\mathbf{u}_{1:T}$ from Eq.~(\ref{eq:sparse}) to Tool~II and
returns the resulting motion together with its executable checks. Starting from pick-and-place, the library at the top
of Fig.~\ref{fig:pipeline} grows as new tasks require new capabilities, and complex behaviors at the bottom of
Fig.~\ref{fig:pipeline} are composed from its primitives.

\textbf{Locomotion.} Walking plans a collision-free pelvis path around scene obstacles and triggers a step whenever a
planted foot drifts too far from its nominal position beneath the pelvis \citep{zhu2026manipsynth}. On stairs and
slopes, footholds are projected onto the local support geometry so that step heights and foot orientations conform to
the terrain.

\textbf{Reaching, grasping and placing.} To grasp an object, a stance search evaluates candidate standing positions,
approach directions and body postures, keeping the lowest-cost stance from which inverse kinematics attains a Tool~I
grasp anchor within joint-limit margins and collision clearances. The arm moves smoothly in joint space through a
pre-grasp waypoint 7\,cm back along the approach axis, and the fingers close as the wrist arrives, each stopping at
contact with the object surface. Once grasped, the object moves rigidly with the holding wrist. Placing lowers the
object straight onto its target pose, opens the fingers and withdraws the hand along the approach direction.

\textbf{Whole-body interaction, postures and composition.} Pushing and pulling slide an object along a planned straight
path with both hands in contact while the trunk leans to follow. Squatting, bending and sitting lower the pelvis and
lean the trunk over planted feet so that the center of mass remains above the support base. Because these deep postures
lie outside the tracker's training distribution, they are composed kinematically onto its base motion. Long-horizon tasks such as multi-room mopping in Fig.~\ref{fig:teaser} and the takeout delivery and laundry room
rollouts in Fig.~\ref{fig:skill-comp} chain skills sequentially by passing the terminal robot configuration and object
state of one skill as the initial state of the next. Because each skill queries the target
embodiment's own kinematics, Tool~I grasps and Tool~II tracker, the same skill abstractions transfer across the G1, H2
and SMPL-X.

\subsection{Executable checks}
\label{sec:checks}

\begin{figure}[t]
\centering
\includegraphics[width=\columnwidth]{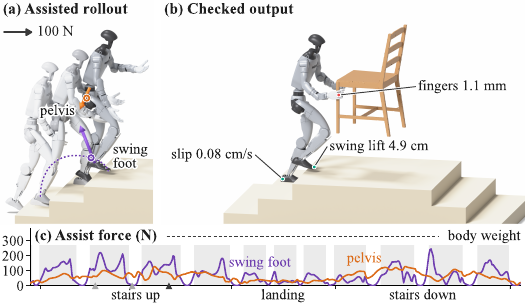}
\caption{\textbf{Assisted rollout and checks} for a G1 carrying a chair over stairs. (a) Capped spring-damper forces
pull the tracker's pelvis (orange) and swinging foot (purple), drawn without the chair, toward their planned poses
(rings). (b) The kept
sequence, with its worst measured values of three checks. (c) The assist forces, with the body weight of 327\,N for scale. Grey marks the swing phases, and the
triangles mark the poses in (a).}
\label{fig:stairs}
\end{figure}

Every synthesized sequence $\tau$ is evaluated automatically by executable checks spanning task completion, contact
geometry, balance and physical limits, with representative measured values for a stair-carrying rollout shown in
Fig.~\ref{fig:stairs}b. \textbf{Task checks} verify goal attainment, including whether manipulated objects reach their
target poses or regions and whether coverage tasks such as mopping sweep the designated floor area. \textbf{Contact
checks} bound hand-object penetration depth, object floating during transport, self-collision across robot links and
unintended collisions with scene geometry.

\textbf{Foot and balance checks} measure stance-foot horizontal sliding and swing-foot ground clearance, such as the
0.08\,cm/s slip and 4.9\,cm swing lift in Fig.~\ref{fig:stairs}b. For postures synthesized without the tracker, such as
sitting or squatting, these checks also verify that the zero-moment point \citep{vukobratovic2004zmp} stays inside the
support polygon. \textbf{Kinematic and dynamic limits} enforce joint-angle margins and joint velocity bounds throughout
every sequence, while inverse dynamics under the held object's load verifies that actuator torques remain within
hardware limits on non-tracker postures.

Rather than returning only a binary pass or fail outcome, every check logs its worst measured value, the offending
frame and the responsible joint or contact pair. Returning this structured report allows the coding agent to pinpoint
whether a failure comes from scene sampling, stance selection or skill parameters and to revise the program directly.

\subsection{Task programs and critique}
\label{sec:agent}

\textbf{Task authoring and unattended scaling.} The coding agent reads the task description together with the skill
library documentation, which specifies each skill's inputs, checks and operating limits. As illustrated by the two
programs in Fig.~\ref{fig:skill-comp}, each task program $P$ consists
of three parts: a scene sampler $p_P$ that randomizes object poses and layouts, a sequence of parameterized skill calls
choosing task-specific settings such as where to stand and which hand to use, and checks of the task's goal. When any
check fails on sampled scenes, the harness returns the diagnostic report to the agent, which revises the program until
the sampled scenes pass. When the library lacks a required capability, the agent adds a new skill together with its own
checks. Once validated, a finished program runs unattended across random seeds to scale data generation, as shown on
the right of Fig.~\ref{fig:pipeline}.

\textbf{Critique-to-check loop.} Checks written in advance inevitably miss defects that nobody thought to measure, such
as an awkward wrist bend at grasp or an unanticipated collision in a new layout. To capture these errors, a critic
reviews rendered rollouts and names what looks wrong in natural language. As indicated in Fig.~\ref{fig:pipeline}, the
critic interface is agnostic to whether remarks come from a vision-language agent or a human reviewer. For each remark,
the coding agent implements a corresponding quantitative measurement $m_c$, calibrates its threshold $\epsilon_c$ on
previously accepted rollouts so that valid historical sequences are not falsely rejected, fixes the responsible skill
or program and adds the check to the shared suite. Task $k$ thus extends both the skill library and the check suite,
\begin{equation}
\mathcal{L}_k=\mathcal{L}_{k-1}\cup\mathcal{S}^{\mathrm{new}}_k,\qquad
\mathcal{C}_k=\mathcal{C}_{k-1}\cup\mathcal{C}(R_k),
\label{eq:growth}
\end{equation}
where $\mathcal{S}^{\mathrm{new}}_k$ holds the added skills and $\mathcal{C}(R_k)$ holds the checks distilled from the
critic's remarks $R_k$. Because every later program inherits $\mathcal{L}_k$ and $\mathcal{C}_k$, new tasks reuse more
skills and catch more defects automatically before critique is needed. Sec.~\ref{sec:exp-cost} follows the
first-attempt pass rate and the critic's errors over development batches.

\section{Experiments}
\label{sec:experiments}

We ask three questions. \textbf{Q1.} With the same objects, does data synthesized directly on the target body exhibit
fewer contact artifacts and smoother, less-sliding motion than human motion capture and contact-aware retargeting?
\textbf{Q2.} At matched total duration, does synthesized data match or exceed real motion capture in grasp and motion
diversity while remaining human-like? \textbf{Q3.} As the coding agent and the critic iterate across development
batches, does the first-attempt pass rate rise while the critic's error rate falls?

\begin{table}[t]
\caption{\textbf{Contact artifacts and motion quality}, scored by the same evaluator across all rows. Lower is better for
all metrics, and bold marks the better value in each pair.}
\label{tab:quality}
\centering
\footnotesize
\setlength{\tabcolsep}{3pt}
\renewcommand{\arraystretch}{1.12}
\begin{tabularx}{\columnwidth}{l>{\raggedright\arraybackslash}Xccccc}
\toprule
\multicolumn{2}{c}{\textbf{Benchmark}} & \multicolumn{3}{c}{\textbf{Contact Artifacts}} & \multicolumn{2}{c}{\textbf{Motion}} \\
\cmidrule(r){1-2} \cmidrule(lr){3-5} \cmidrule(l){6-7}
\begin{tabular}{@{}l@{}}Objects\end{tabular} &
\begin{tabular}{@{}l@{}}Source\end{tabular} &
\begin{tabular}{@{}c@{}}Pen$_{2\mathrm{mm}}$\\{\scriptsize\%\,$\downarrow$}\end{tabular} &
\begin{tabular}{@{}c@{}}Depth\\{\scriptsize cm\,$\downarrow$}\end{tabular} &
\begin{tabular}{@{}c@{}}Float\\{\scriptsize\%\,$\downarrow$}\end{tabular} &
\begin{tabular}{@{}c@{}}Jerk\\{\scriptsize m/s$^3$\,$\downarrow$}\end{tabular} &
\begin{tabular}{@{}c@{}}Slide\\{\scriptsize cm/s\,$\downarrow$}\end{tabular} \\
\midrule
\multicolumn{7}{l}{\textbf{SMPL-X}} \\[1.5pt]
\multirow{2}{*}{GRAB}  & Mocap~\citep{taheri2020grab} & 52.4 & 0.27 & 0.6 & 36 & 4.6 \\
                       & \cellcolor{gray!10}InterHarness & \cellcolor{gray!10}\textbf{23.4} & \cellcolor{gray!10}\textbf{0.07} & \cellcolor{gray!10}\textbf{0.0} & \cellcolor{gray!10}\textbf{22} & \cellcolor{gray!10}\textbf{4.2} \\
\addlinespace[2.5pt]
\multirow{2}{*}{OMOMO} & Mocap~\citep{li2023omomo}    & 30.8 & 0.48 & 11.4 & 41 & 3.3 \\
                       & \cellcolor{gray!10}InterHarness & \cellcolor{gray!10}\textbf{22.7} & \cellcolor{gray!10}\textbf{0.06} & \cellcolor{gray!10}\textbf{0.0} & \cellcolor{gray!10}\textbf{28} & \cellcolor{gray!10}\textbf{3.2} \\
\midrule
\multicolumn{7}{l}{\textbf{Unitree G1 with Revo2 hands}} \\[1.5pt]
\multirow{2}{*}{GRAB}  & UMR~\citep{cao2026umr}       & 45.5 & 0.28 & 10.4 & 34 & 4.6 \\
                       & \cellcolor{gray!10}InterHarness & \cellcolor{gray!10}\textbf{0.5} & \cellcolor{gray!10}\textbf{0.04} & \cellcolor{gray!10}\textbf{0.0} & \cellcolor{gray!10}\textbf{31} & \cellcolor{gray!10}\textbf{4.0} \\
\addlinespace[2.5pt]
\multirow{2}{*}{OMOMO} & UMR~\citep{cao2026umr}       & 29.6 & 0.61 & 34.9 & 207 & 22.7 \\
                       & \cellcolor{gray!10}InterHarness & \cellcolor{gray!10}\textbf{0.9} & \cellcolor{gray!10}\textbf{0.03} & \cellcolor{gray!10}\textbf{1.0} & \cellcolor{gray!10}\textbf{41} & \cellcolor{gray!10}\textbf{0.3} \\
\midrule
\multicolumn{7}{l}{\textbf{Unitree H2 with Sharpa Wave hands}} \\[1.5pt]
\multirow{2}{*}{GRAB}  & UMR~\citep{cao2026umr}       & 46.7 & 0.32 & 12.3 & 32 & 4.6 \\
                       & \cellcolor{gray!10}InterHarness & \cellcolor{gray!10}\textbf{0.7} & \cellcolor{gray!10}\textbf{0.03} & \cellcolor{gray!10}\textbf{0.0} & \cellcolor{gray!10}\textbf{29} & \cellcolor{gray!10}\textbf{4.1} \\
\addlinespace[2.5pt]
\multirow{2}{*}{OMOMO} & UMR~\citep{cao2026umr}       & 30.5 & 0.54 & 33.0 & 167 & 19.6 \\
                       & \cellcolor{gray!10}InterHarness & \cellcolor{gray!10}\textbf{0.8} & \cellcolor{gray!10}\textbf{0.05} & \cellcolor{gray!10}\textbf{1.0} & \cellcolor{gray!10}\textbf{35} & \cellcolor{gray!10}\textbf{0.2} \\
\bottomrule
\end{tabularx}
\end{table}

\begin{figure*}[t]
\centering
\includegraphics[width=\textwidth]{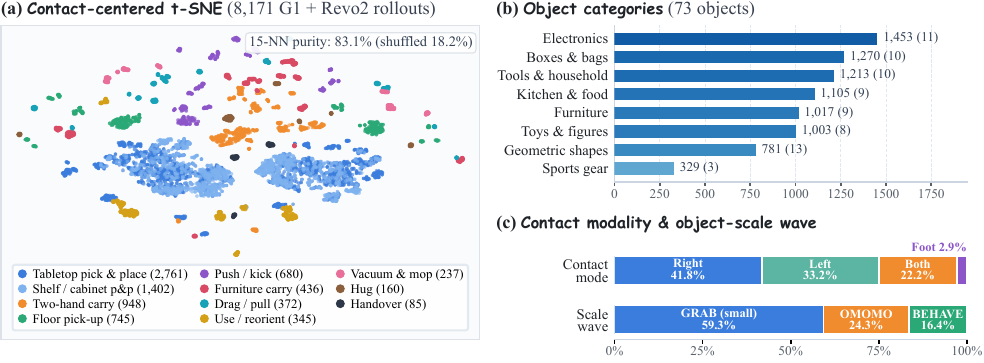}
\caption{\textbf{Structure and composition of the verified G1 + Revo2 object-interaction corpus.} \emph{(a)} Contact-centered
t-SNE of 8,171 verified rollouts across 171 task sets and 11 interaction classes from 40-D PCA embeddings of hand-object
contact, palm and finger poses, and object height, tilt and travel aligned to grasp and release, achieving 83.1\% 15-NN
class purity against 18.2\% with shuffled labels. \emph{(b)} Rollout and unique-object counts across 8 categories (73
objects). \emph{(c)} Shares across contact modalities and the GRAB \citep{taheri2020grab}, OMOMO \citep{li2023omomo}
and BEHAVE \citep{bhatnagar2022behave} benchmarks.}
\label{fig:tsne}
\end{figure*}

\subsection{Setup}
\label{sec:exp-setup}

\textbf{Objects and bodies.} We use the objects of GRAB \citep{taheri2020grab}, small objects used at a table with
articulated fingers, and of OMOMO \citep{li2023omomo}, larger objects such as boxes, chairs and a floor lamp moved
across a room without finger motion. We compare on SMPL-X, the body the mocap was captured on, on the Unitree G1 with
Revo2 hands and on the Unitree H2 with Sharpa Wave hands. InterHarness synthesizes its own tasks with the same meshes,
excluding mirrored sequences.

\textbf{Agents.} We use Claude Code running Claude Opus 5.5 and Fable 5.2 as the coding agent, and a separate model
instance that sees only rendered rollouts as the critic. Nothing in the harness is specific to these models.

\textbf{Baselines.} On SMPL-X the baseline is the mocap itself. On the G1 and H2, both datasets are retargeted with UMR
\citep{cao2026umr}, which preserves body-object contacts. Because UMR natively retargets body joints only, we extend
the same correspondence-based retargeting formulation to the Revo2 and Sharpa Wave fingers.

\textbf{Metrics.} A single unified evaluator scores all sources at 30\,Hz using joint trajectories together with the
object's pose and original mesh, automatically inferring stance feet and object-transport intervals from geometry rather
than dataset-specific annotations.
Pen$_{2\mathrm{mm}}$ is the share of frames with a hand more than 2\,mm inside the object. Float is the
share of transport frames with no body part within 5\,mm of the object. From HUMOTO \citep{lu2025humoto} we take
Depth, the deepest point of the object inside any body part, averaged over frames, and Jerk, the mean rate of change
of the joints' acceleration, which measures jitter. Slide is the mean horizontal speed of feet within 2\,cm of the
floor.

\subsection{Contact and motion quality (Q1)}
\label{sec:exp-quality}

On both the G1 and H2, our data has fewer artifacts than the retargeted mocap on every metric
(Table~\ref{tab:quality}). On the G1, UMR leaves a hand more than 2\,mm inside the object in 45.5\% and 29.6\% of the
frames and the object floating in 10.4\% and 34.9\% of the transport frames, against at most 1.0\% for ours. The same
gap holds on the H2 with 22-DoF Sharpa Wave hands, where UMR incurs 46.7\% and 30.5\% penetration and 12.3\% and 33.0\%
floating, whereas InterHarness keeps penetration under 0.8\% and floating at most 1.0\% while cutting OMOMO Jerk from
167 to 35\,m/s$^3$ and Slide from 19.6 to 0.2\,cm/s. On SMPL-X, our data also improves on the mocap across every metric,
with zero floating frames, shallower penetration and lower Jerk and Slide. We note that our sequences are filtered by
InterHarness's executable checks, several of which constrain quantities closely related to these metrics, whereas the
mocap and UMR baselines are evaluated directly without such filtering.

\subsection{Diversity and human-likeness (Q2)}
\label{sec:exp-diversity}

For Table~\ref{tab:diversity}, we match total duration on each benchmark by randomly subsampling the mocap and our data
ten times and reporting the mean. Each clip spans an interval of object motion. Grasps/obj.\ counts distinct placements
of the holding wrists and forearms in the object frame at motion onset, clustered with translation and orientation
thresholds of 5\,cm and 45$^\circ$ after normalizing by object scale. Following HUMOTO \citep{lu2025humoto}, Diversity
is the normalized entropy over 64 $k$-means clusters of relative wrist-and-object trajectories fit jointly across
sources. Human-like is a 1--5 rating of rendered SMPL-X clips by an independent vision-language judge from a different
model family than our critic, scored blind to the source. Our data achieves higher motion diversity than mocap on both
benchmarks and more distinct grasps per GRAB object, though slightly fewer per OMOMO object. The blind judge rates real
mocap at 5.0 and our clips at 4.8 on GRAB and 4.5 on OMOMO.

Fig.~\ref{fig:tsne} and Table~\ref{tab:corpus} summarize the broader corpus of 8,171 verified G1 + Revo2 rollouts over
171 verified task sets, 73 objects and 54.3\,h from the GRAB, OMOMO and BEHAVE \citep{bhatnagar2022behave} object
benchmarks. These 54.3\,h exclude stair climbing, squatting, sitting and multi-room tasks of up to 190\,s, which together bring the
full verified G1 corpus beyond 70\,h. Contact-centered features separate the 11 interaction classes with 83.1\% 15-NN
purity against 18.2\% for shuffled labels, spanning 41.8\% right-hand, 33.2\% left-hand, 22.2\% bimanual and 2.9\%
foot-kick interactions.

\begin{table}[t]
\caption{\textbf{Diversity and human-likeness} over ten duration-matched subsamples. Human-like is scored on SMPL-X and
the others on the G1. Bold marks the better value.}
\label{tab:diversity}
\centering
\footnotesize
\setlength{\tabcolsep}{3pt}
\renewcommand{\arraystretch}{1.12}
\begin{tabularx}{\columnwidth}{l>{\raggedright\arraybackslash}Xccc}
\toprule
Objects & Source & Grasps/obj.\,$\uparrow$ & Diversity\,$\uparrow$ & Human-like\,$\uparrow$ \\
\midrule
\multirow{2}{*}{GRAB}  & Mocap~\citep{taheri2020grab} & 8.3 & 0.82 & \textbf{5.0} \\
                       & \cellcolor{gray!10}InterHarness & \cellcolor{gray!10}\textbf{9.5} & \cellcolor{gray!10}\textbf{0.86} & \cellcolor{gray!10}4.8 \\
\addlinespace[2.5pt]
\multirow{2}{*}{OMOMO} & Mocap~\citep{li2023omomo}    & \textbf{10.0} & 0.81 & \textbf{5.0} \\
                       & \cellcolor{gray!10}InterHarness & \cellcolor{gray!10}9.0 & \cellcolor{gray!10}\textbf{0.85} & \cellcolor{gray!10}4.5 \\
\bottomrule
\end{tabularx}
\end{table}

\begin{table}[t]
\caption{\textbf{Verified G1 + Revo2 object-interaction corpus} in Fig.~\ref{fig:tsne}. Unique objects total 73 across
benchmarks, and stair climbing, squatting, sitting and multi-room tasks bring the G1 total past 70\,h.}
\label{tab:corpus}
\centering
\footnotesize
\setlength{\tabcolsep}{2.8pt}
\renewcommand{\arraystretch}{1.12}
\begin{tabularx}{\columnwidth}{>{\raggedright\arraybackslash}Xccccc}
\toprule
Object benchmark & Sets & Objs. & Rollouts & Dur.\,(h) & Mean\,(s) \\
\midrule
GRAB small \citep{taheri2020grab}       & 33  & 46 & 4,845 & 31.0 & 23.1 \\
OMOMO large \citep{li2023omomo}         & 72  & 15 & 1,985 & 13.8 & 25.0 \\
BEHAVE med. \citep{bhatnagar2022behave} & 66  & 17 & 1,341 &  9.5 & 25.4 \\
\midrule
\rowcolor{gray!10}
\textbf{Core object corpus}             & \textbf{171} & \textbf{73} & \textbf{8,171} & \textbf{54.3} & \textbf{23.9} \\
\bottomrule
\end{tabularx}
\end{table}

\begin{figure*}[t]
\centering
\includegraphics[width=\textwidth]{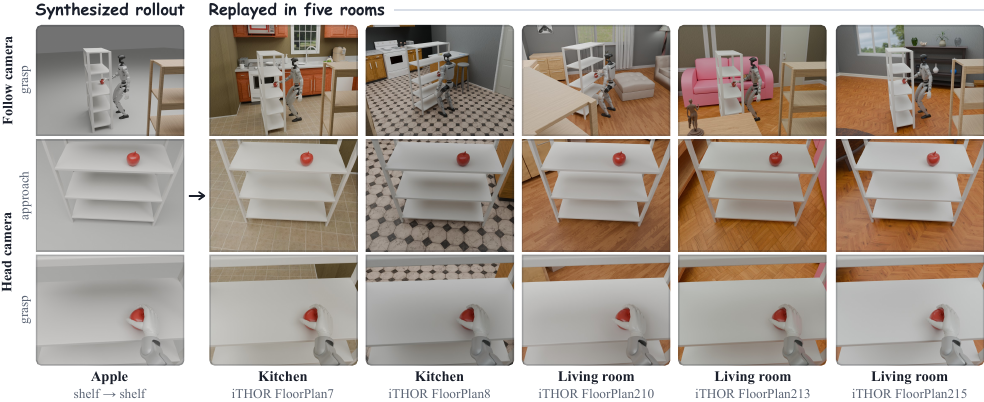}
\caption{\textbf{Scene replay for egocentric visual data.} \emph{Left:} a verified G1 rollout synthesized in a minimal
scene, transferring an apple from one shelf to another, shown from a third-person follow camera and the robot's
egocentric head camera during approach and grasp. \emph{Right:} the same rollout replayed across five furnished iTHOR
rooms \citep{kolve2017ai2thor} and rendered in Blender Cycles, yielding diverse backgrounds, flooring and lighting while
preserving the verified whole-body and finger contacts.}
\label{fig:egocentric}
\end{figure*}

\begin{figure}[t]
\centering
\includegraphics[width=\columnwidth]{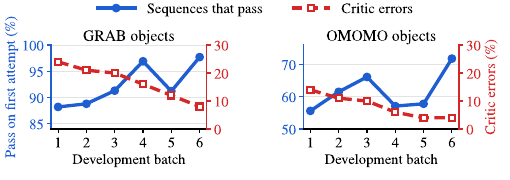}
\caption{\textbf{The agent and the critic over development batches} of the G1 data. Pass is the share of kept runs that
passed every check of their batch on the first attempt, an upper bound since runs that never passed were dropped.
Critic errors are the share of reviewed rollouts the critic misjudges.}
\label{fig:coevo}
\end{figure}

\subsection{Critique and checks (Q3)}
\label{sec:exp-cost}

We follow the G1 data over its development batches. Within a batch the critic reviews rendered rollouts of the full
pipeline, from planning through the tracker to composition and inverse-kinematics refinement, the coding agent converts
its remarks into checks, and human annotators inspect a sampled subset to count missed defects and false alarms. Over
six batches critic errors fall from 24\% to 8\% and from 14\% to 4\% on the GRAB and OMOMO objects, while the
first-attempt pass rate rises overall from 88\% to 98\% and from 56\% to 72\% (Fig.~\ref{fig:coevo}). Typical defects
turned into permanent checks include excessive wrist twist at approach and fingers grazing a shelf during pre-grasp,
with each threshold calibrated on accepted rollouts so that new checks catch regressions without invalidating earlier
batches.

\subsection{Scene replay for egocentric rendering}
\label{sec:exp-ego}

Synthesizing motion in minimal simulation scenes decouples physical verification from photorealistic appearance. Because
each retained sequence $\tau$ records full body, hand and object trajectories, a verified rollout can be replayed across
diverse indoor environments without re-planning or re-running the tracker. As shown in Fig.~\ref{fig:egocentric}, we
embed synthesized G1 rollouts together with their local supporting fixtures, such as shelves or tables, onto
collision-free footprints inside furnished iTHOR rooms \citep{kolve2017ai2thor} and render them in Blender Cycles from
a third-person follow camera and the robot's egocentric head camera, preserving the verified contacts while varying room
layout, background clutter and lighting. Beyond shelf transfers, the same replay pipeline renders both small-object
tasks and large-object loco-manipulation across kitchens and living rooms, supplying paired egocentric RGB observations
and whole-body actions for visuomotor policy learning.

\section{Conclusion}
\label{sec:conclusion}

We presented InterHarness, in which a coding agent synthesizes whole-body dexterous loco-manipulation data directly on
the target body, without human teleoperation or video of the task. InterHarness plans each task on the body's own kinematics, keeps only grasps that hold in
physics on its own hands, and serves a G1, an H2 and SMPL-X with one harness. With the same objects on the G1 and H2, a hand penetrates the
object or the object floats for at most 1\% of the time in our data, against up to 47\% in retargeted motion capture. At matched duration our data is also more diverse than the mocap and nearly as human-like. Each remark of a vision-language critic
becomes a check for every later program, and each new task mostly reuses skills that earlier tasks built, yielding over 70\,h of verified G1 data in one week. Verified
rollouts can further be replayed across furnished indoor rooms to render diverse egocentric RGB observations alongside
whole-body actions. We hope that
InterHarness will greatly lower the cost of humanoid-object interaction data and let it be synthesized at scale beyond
the distribution of existing human data while keeping its quality.

\textbf{Limitations.} Whole-body motions outside the tracker's training distribution, such as squatting and sitting, and
most arm motions are planned kinematically, the held object moves rigidly with the hand, and on stairs the tracker
requires assisting wrenches. InterHarness targets
functional data, defined by the task it accomplishes. It cannot yet synthesize style-driven data, such as humanoid tennis in a
professional style \citep{huang2026adapt}, because neither a program nor a check can capture a style that is hard to
put into words. Finally, we evaluate the synthesized data itself rather than downstream policies. Training robot policies or interaction generators on it is left
to future work.


\bibliography{references}

\end{document}